\pdfoutput=1

\documentclass[10pt,twocolumn,letterpaper]{article}

\usepackage[pagenumbers]{cvpr} %

\usepackage{graphicx}
\usepackage{booktabs}
\usepackage{multirow}
\usepackage{algorithm}
\usepackage{algpseudocode}
\usepackage{bm}
\usepackage{rotating}
\usepackage{nicematrix}
\usepackage{makecell}
\usepackage{afterpage}
\usepackage{stfloats}   %
\usepackage{cuted}

\definecolor{cvprblue}{rgb}{0.21,0.49,0.74}
\usepackage[pagebackref,breaklinks,colorlinks,allcolors=cvprblue]{hyperref}

\def\paperID{290} %
\def\confName{3DV\xspace}
\def\confYear{2027\xspace}

\title{GHOST: Geometric Human Out-of-sync Spatio-Temporal Reconstruction}

\author{Tommaso Nanni \quad   Marc Pollefeys \quad  Sunghwan Hong\\
ETH Zurich\\
{\tt\small tnanni@ethz.ch  \quad marc.pollefeys@inf.ethz.ch\quad sunghwan.hong@ai.ethz.ch}
}

\begin{document}

\makeatletter
\let\oldmaketitle\@maketitle
\renewcommand{\@maketitle}{%
  \oldmaketitle\par\medskip
  \centering
  \includegraphics[width=\textwidth]{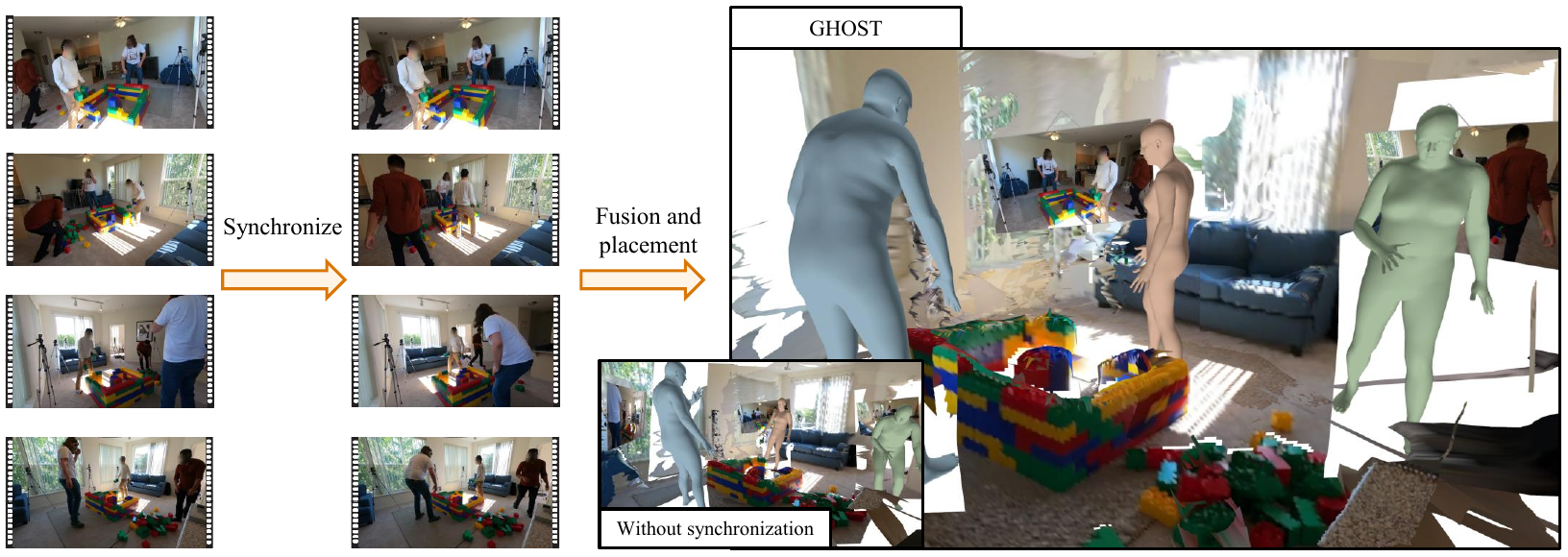}
  \captionof{figure}{\textbf{GHOST. } Given a set of multi-view, unsynchronized, uncalibrated videos, GHOST synchronizes them and reconstructs the scene and the humans. We visually compare GHOST's reconstruction with and without temporal synchronization, outlining the higher reconstruction quality gained after temporally aligning the videos.}
  \label{fig:teaser}\par\medskip
}
\makeatother

\maketitle

\begin{abstract}
Virtually every multi-view human reconstruction method assumes its input videos are already synchronized --- true in a genlocked studio, but not in the casual multi-view setting. We introduce GHOST, a method for multi-view human reconstruction from unsynchronized videos. GHOST estimates every body independently per view, so the input frames need not correspond to the same instant, and the temporal offsets can be recovered afterwards from the estimated poses themselves, through a geodesic distance between per-person body poses across views, with a mean error below one frame and without any hardware assumption. Only then does fusion happen, through a geodesic median, with scene geometry estimated separately and used to place the result in a shared, metric world. Every component is either a frozen off-the-shelf model or a deterministic geometric step, so GHOST generalizes across datasets without task-specific training or per-scene optimization of cameras and bodies. Aggregating in this way across views matches or exceeds heavier alternatives, including optimization-based methods, reducing PA-MPJPE on RICH from 35.0 to 25.4 mm compared to DuoMo and outperforming CHROMM on RICH world placement metrics. On Ego-Exo4D and EgoHumans, GHOST exceeds HSfM's fully optimized output on every metric and improves over CHROMM on pose accuracy, at closely comparable single-frame world placement.
\end{abstract}    
\section{Introduction}
\label{sec:intro}
Multi-view 3D human reconstruction is a problem of growing relevance due to its wide range of applications across several fields, spanning AR/VR \citep{lin2026mon3trmonocular3dtelepresence, Chen_2026}, sports performance analysis \citep{jiang2024worldpose, yeung2025athletepose3dbenchmarkdataset3d, feiz2025multipersonphysicsbasedposeestimation}, motion analysis for healthcare and rehabilitation \citep{cotton2025biomechanicalreconstructionconfidenceintervals, DSouza2024}, and humanoid robot learning from human motion \citep{fu2024humanplushumanoidshadowingimitation, cheng2024expressivewholebodycontrolhumanoid}. The main advantage of multi-view reconstruction over single-camera methods is twofold: it resolves the scale and depth ambiguity that makes monocular reconstruction fundamentally underdetermined, and it merges information from multiple sources, making it robust against occlusions. Realizing this advantage, however, has so far come at a cost: recent multi-view methods, whether feed-forward or optimization-based, either operate on a single timestamp \cite{DBLP:conf/cvpr/MullerCZYMK25, rojas2025hamst3rhumanawaremultiviewstereo, zhu2024muc} or assume synchronized inputs \citep{ kim2026chromm, liu2026trophies}. This assumption holds in controlled environments such as a motion-capture studio, where cameras are genlocked \citep{joo2016panopticstudiomassivelymultiview, h36m_pami}, and otherwise has to be enforced by ad-hoc postprocessing: even recent multi-view human reconstruction work relies on an external application to synchronize the recordings in its own in-the-wild demonstration \cite{DBLP:conf/cvpr/MullerCZYMK25}. Neither route is available in the setting where multi-view capture would be the most useful: several independent cameras pointed at the same scene with no shared clock.

\noindent To this end we propose GHOST, \textbf{G}eometric \textbf{H}uman \textbf{O}ut-of-sync \textbf{S}patio-\textbf{T}emporal Reconstruction, a method for multi-view human reconstruction from unsynchronized videos. GHOST estimates each body independently in every view with SAM $3$D Body \cite{yang2026sam3dbody}, recovers the temporal offset between cameras from the estimated poses themselves, and fuses the aligned per-view estimates into a single body through a geodesic median. Camera pose and metric scale, estimated separately through VGGT-$\Omega$ \cite{wang2026vggtomega} and MapAnything \cite{keetha2026mapanything}, place the result in a shared, metric world. Every stage is either a frozen model or a deterministic geometric step, so the pipeline runs feed-forward and needs neither training nor per-scene optimization of cameras or body parameters.

\noindent We build GHOST on two insights. The first is that the human body itself can serve as a temporal calibration signal, similarly to what has been proposed by \cite{Choi_2025_ICCV}, letting us synchronize video without any hardware assumption. The second is that most of the difficulty in aggregating multi-view body estimates lies in obtaining consistent, metric camera geometry to fuse them into.
\noindent We evaluate our method on RICH \cite{Huang:CVPR:2022}, EgoHumans \cite{khirodkar2023egohumans4dmultiviewmultihuman}, and Ego-Exo4D \cite{grauman2024egoexo4dunderstandingskilledhuman}. GHOST outperforms every competitor on RICH on all metrics for which competitor numbers are available, and achieves the best pose accuracy on both EgoHumans and Ego-Exo4D, trailing only CHROMM on single-frame world placement. We further compare our synchronization algorithm to VisualSync \cite{liu2025visualsync}, a state-of-the-art general-purpose method for video synchronization, achieving superior performance on a subset of RICH and EgoHumans.

\noindent Our contributions are:
\begin{itemize}
    \item A temporal synchronization method for multi-person multi-view videos based on cross-view joint rotation matching, without relying on external hardware or a shared clock;
    \item A feed-forward pipeline for multi-person 3D reconstruction from unsynchronized videos, a setting prior multi-view human reconstruction methods do not address, that composes frozen off-the-shelf models with deterministic geometric aggregation, requiring no task-specific training and no per-scene optimization of cameras and body parameters;
    \item  State-of-the-art pose reconstruction on RICH, EgoHumans, and Ego-Exo4D and synchronization accuracy within one frame on RICH and EgoHumans, with ablation studies isolating the contribution of each component of our pipeline.
\end{itemize}

\section{Related work}
\label{sec:relwork}

\begin{figure*}[t]
    \centering
    \includegraphics[width=\linewidth]{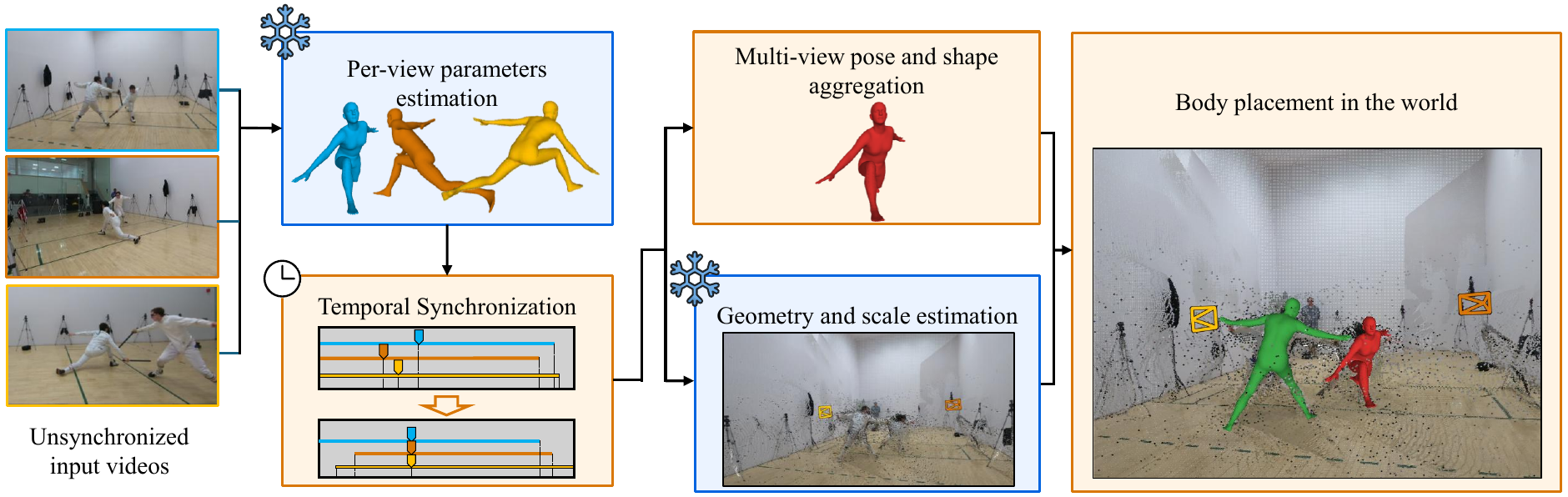}
    \caption{\textbf{Overview of GHOST.} Per-view body parameters are extracted by frozen off-the-shelf models and feed the temporal synchronization stage and the aggregation step, while camera pose and metric scale are estimated separately after synchronization and used to place the aggregated body in a shared metric world. Blue boxes represent the frozen foundation models, orange boxes the deterministic algorithms.}
    \label{fig:pipeline}
\end{figure*}

\textbf{Single-view human mesh recovery.} Methods recovering SMPL/SMPL-X \cite{SMPL:2015, SMPL-X:2019} parameters from a single image span direct regression from image features \cite{hmrKanazawa17, goel2023humans4dreconstructingtracking, ExPose:2020, cai2024smplerxscalingexpressivehuman, DBLP:conf/eccv/BaradelAGBWRL24}, optimization-based fitting \cite{Bogo:ECCV:2016}, and hybrids of the two \cite{kolotouros2019spin, li2022cliffcarryinglocationinformation}, all relying on large-scale annotated, pseudo-annotated and synthetic data \cite{h36m_pami, lin2015microsoftcococommonobjects, mono-3dhp2017, joo2021exemplarfinetuning3dhuman, moon2022neuralannotneuralannotator3d, tesch2025bedlam2, Black_CVPR_2023}. Video extensions add temporal context to recover global, world-grounded trajectories rather than per-frame camera-relative poses \cite{kocabas2020vibevideoinferencehuman, yuan2022glamrglobalocclusionawarehuman, ye2023slahmr, shin2024wham, song2026metrichmsr, zhao2026onlinehmr, wang2026duomo, li2026unish, chen2026human3r}. We build on SAM $3$D Body \cite{yang2026sam3dbody}, which regresses MHR \cite{MHR:2025} parameters directly from a single image via a transformer decoder. Every single-view method shares an inherent scale ambiguity: monocular projection collapses the depth axis, making metric-scale reconstruction underdetermined. This motivates multi-view approaches.

\noindent\textbf{Multi-view human pose estimation.} Multi-view methods typically assume calibrated cameras and either triangulate independent per-view estimates \cite{iskakov2019learnabletriangulationhumanpose, dong2021fastpami} via DLT \cite{10.5555/375372}, aggregate evidence in a shared 3D voxel grid \cite{tu2020voxelposemulticamera3dhuman}, or fuse multi-view features directly through geometrically-guided attention \cite{DBLP:conf/cvpr/HeYFY20a, wang2021directmultiviewmultiperson3d}. Two properties limit them: known calibration, unavailable in casual capture, and a skeletal output that carries no shape.

\noindent\textbf{Human reconstruction from multi-view uncalibrated input.} Closer to our setting, recent work fits parametric bodies without calibration. Several methods leverage per-scene optimization: bundle-adjustment over re-identification, cameras and skeletons \cite{DBLP:conf/bmvc/XuK22}, joint optimization of cameras and SMPL parameters \cite{DBLP:conf/cvpr/MullerCZYMK25} and its video extension with a global alignment stage \cite{liu2026trophies}, iterative heatmap-based refinement \cite{DBLP:conf/cvpr/MatsubaraN25}, and automatic calibration modules wrapped around off-the-shelf predictors \cite{DBLP:conf/wacv/YinL0ZY25}. PME \cite{DBLP:journals/corr/abs-2312-01561} treats re-identification as a clustering problem, but outputs skeletons instead of SMPL parameters. Feed-forward alternatives avoid the optimization cost: HAMSt3R \cite{rojas2025hamst3rhumanawaremultiviewstereo} extends MASt3R \cite{leroy2024groundingimagematching3d} to human-centric scenes but outputs dense pointmaps, and MUC \cite{zhu2024muc} fuses uncalibrated views by reweighting per-joint contributions. Closest to our work, CHROMM \cite{kim2026chromm}  and AHAP \cite{DBLP:journals/corr/abs-2602-23951} estimate cameras, bodies, and scene geometry in a single feed-forward pass, additionally resolving cross-view person correspondence. GHOST instead keeps camera and scale estimation separate from pose aggregation, reusing frozen off-the-shelf feed-forward models for the former and aggregating the latter with a parameter-free geodesic median; we neither train any component nor optimize per scene, and unlike all of the above, we do not assume the input videos are already synchronized.

\noindent\textbf{Temporal synchronization.} Early approaches exploit epipolar geometry \cite{8100076, li2020reconstruction3dflighttrajectories}, but are limited to static cameras and require solid cross-view correspondences; audio-based methods \cite{iashin2024synchformerefficientsynchronizationsparse, 10.1145/1291233.1291367} require a clean, shared audio track, rarely available in the wild. More recent work instead uses the human body itself as a view-invariant calibration signal \cite{10.1145/3503161.3547766, javia2023posesyncrobustposebased}. \citet{Choi_2025_ICCV} use Dynamic Time Warping over estimated poses to find pairwise offsets, then combine them into a global alignment. General-purpose methods that do not assume a human subject \cite{liu2025visualsync, kim2024syncnerfgeneralizingdynamicnerfs} generalize further, at the cost of losing this domain-specific signal. Building on the human-as-calibration line of work, we match joint rotations rather than root-relative positions, and solve globally, as detailed in \Cref{subsec:sync}.
\section{Methods}
\label{sec:methods}
\subsection{Problem formulation}
\label{subsec:probform}
GHOST takes as input an uncalibrated, unsynchronized set of $K$ videos $S = \{V_k\}_{k=1}^K$ of the same scene with known within-view and cross-view identities, the same frame rate and a minimum overlap of $\omega = 100$ frames as in \cite{lee2025synctrack4dcrossvideomotionalignment} to provide a strong enough signal to the temporal synchronization algorithm. The goal is to recover, for every person and every frame, a SMPL-X mesh placed in a shared, metric world. \Cref{fig:pipeline} gives an overview of our method.

\subsection{Per-view body parameter estimation}
\label{subsec:initialization}
For every camera $k$ and frame $t$, we detect and track people with SAM $3$ \cite{carion2025sam3segmentconcepts}. For every track we extract per-view, per-frame MHR parameters with SAM $3$D Body \cite{yang2026sam3dbody}, which we later convert to SMPL-X through an optimization-based converter released with MHR, obtaining estimated pose $\hat{\vartheta}^t_{p,k}$ and shape $\hat{\beta}^t_{p,k}$. SAM $3$D Body also outputs $2$D keypoints $\text{kp}^t_{p,k}$ corresponding to the MHR$70$ \cite{MHR:2025} convention. For each joint $j$ we additionally estimate a confidence $w^t_{p,k,j}$ defined as the fraction of the $8$ mesh vertices closest to the joint that are not occluded, reflecting how reliable the joint's estimate is in the specific view.

\subsection{Temporal synchronization}
\label{subsec:sync}
Once we have per-person, per-frame, per-view body parameters, we estimate, for each camera, a temporal offset $t_k$, defined as the index of the frame of $V_k$ that coincides with frame $0$ of the reference video $V_1$ (or vice versa if the offset is negative), setting $t_1 = 0$ since otherwise the problem would be underdetermined. We synchronize videos by matching per-joint rotations across views under an SO$(3)$ geodesic distance, weighting each match by per-joint confidence, and recovering a globally consistent set of starting times through a cycle-consistency-weighted least-squares solve. We match rotations rather than the root-relative positions used by \cite{Choi_2025_ICCV} because a joint's position is determined by the rotation of all its ancestors, so a single bad estimate displaces the whole subtree beneath it, while each rotation is independent of the rest of the chain. We run ablation studies on our algorithm in the supplementary material (Section 10).

\noindent\textbf{Pairwise cost matrix.} Denoting as $R^t_{p,k,j} \in SO(3)$ the  rotation matrix of joint $j$ for person $p$ at frame $t$ in camera $k$, for every pair of distinct videos $V_{k_1}, V_{k_2}$ of lengths $T_{k_1}, T_{k_2}$, for every person present in both views (dropping the person index $p$ for ease of notation), we compute their pairwise cost matrix $C^{k_1, k_2} \in \mathbb{R}^{T_{k_1}\times T_{k_2}}$ whose entry at $(m,n)$ is:
\begin{equation}
    C^{k_1,k_2}_{(m,n)} = \left( \dfrac{\displaystyle\sum_{j\in J_{\text{sync}}} \Omega^{m,n}_{k_1,k_2,j} \cdot d_{\text{geo}}\!\left(R_{k_1,j}^{m}, R_{k_2,j}^{n}\right)}{\displaystyle\sum_{j\in J_{\text{sync}}} \Omega^{m,n}_{k_1,k_2,j} + \epsilon} \right)^{2},
\end{equation}
where $\Omega^{m,n}_{k_1,k_2,j} = w^m_{k_1,j} \cdot w^n_{k_2,j} $, $J_{\text{sync}}$ is the set of joints we use for synchronization, corresponding to body and hand joints of SMPL-X, $\epsilon = 10^{-8}$ is a small constant and 
\begin{equation}
\label{eq:geodesicdist}
d_\text{geo}(R_1, R_2) = \arccos\left(\frac{\text{trace}(R_1^{\top} R_2) - 1}{2}\right)
\end{equation}
is the angular distance between any two rotation matrices $R_1, R_2$.\\
When the denominator falls below $\eta = 10^{-4}$, the frame pair is considered uninformative and the cost is set to infinity.

\noindent\textbf{Offset selection.} Once the cost matrix has been computed, for every candidate offset $\delta \in \{-(T_{k_1}-1), \dots, T_{k_2}-1\}$ we scan the diagonal in which $n-m = \delta$ and compute the median cost $s_{\delta,p}^{k_1, k_2}$. Computing the median makes the estimate more robust to short tracks that happen to overlap for only a few frames. A constant offset per camera corresponds to a single diagonal of the cost matrix, so we scan diagonals rather than all paths, reducing computational cost. We then compute the global pairwise cost as 
\begin{equation}
    S_\delta^{k_1, k_2} = \frac{1}{|\mathcal{P}_\delta|}\sum_{p \in \mathcal{P}_\delta} s_{\delta, p}^{k_1, k_2},
\end{equation}
where $\mathcal{P}_\delta$ is the set of people with at least $\omega$ frames overlap at that specific $\delta$, and then choose the pairwise offset $\delta^{k_1, k_2} = \operatorname{argmin}_\delta\{S_\delta^{k_1, k_2}\}$, setting $\delta^{k_2, k_1} = - \delta^{k_1, k_2}$.

\noindent\textbf{Global offset estimation.} We compute pairwise offsets for all the $\mathcal{N} = \binom{K}{2}$ pairs of videos, but we need to make them consistent if $K\ge3$. Ideally, for every triplet of distinct cameras it should hold that 
\begin{equation}
    \delta^{k_1, k_2} + \delta^{k_2, k_3} - \delta^{k_1, k_3} = 0,
\end{equation}
but this constraint does not necessarily hold. We thus compute a residual for every pair 
\begin{equation}
    \text{res}^{k_1, k_2} = \frac{1}{K-2}\sum_{k_3 \ne k_1, k_2} |\delta^{k_1, k_2} + \delta^{k_2, k_3} - \delta^{k_1, k_3}|,
\end{equation}
and assign a weight to each pairwise offset
\begin{equation}
    \tau^{k_1, k_2} = \frac{1}{1 + \text{res}^{k_1, k_2}}.
\end{equation}
With $t_1 = 0$, we formulate our problem as a weighted least-squares (WLS) problem minimizing the loss function
\begin{equation}
\label{eq:loss}
    \mathcal{L}(t_2, \dots, t_{K}) = \sum_{\substack{k_1 < k_2}} \tau^{k_1,k_2} \left( t_{k_2} - t_{k_1} - \delta^{k_1,k_2} \right) ^2.
\end{equation}
We solve this standard WLS problem in closed form, shifting the resulting offsets if any is negative. Pseudocode and the derivation are in the supplementary material (Section 6).

\subsection{Geometry and scale estimation}
\label{subsec:geometry}
\textbf{Geometry estimation.} Once the videos are temporally aligned, we estimate the relative pose of the $K$ cameras and their intrinsics. We employ VGGT-$\Omega$ \cite{wang2026vggtomega} to estimate the scene depth maps and camera poses for every frame in the first camera's coordinate system, which we take as the world frame. 
Although achieving state-of-the-art performance on reconstruction tasks, VGGT-$\Omega$ does not output metric-scale depth maps and camera poses. 

\noindent\textbf{Metric scale recovery.} We recover metric scale with MapAnything \cite{keetha2026mapanything}, a feed-forward reconstruction model which predicts metric-scale camera poses and depth maps, and use it only for the scale factor, keeping VGGT-$\Omega$'s geometry. We run MapAnything on the same input images used for VGGT-$\Omega$, without conditioning on already computed depth maps or camera poses, and we recover the scale factor at frame $t$, $\hat{s}^t$, as the median of ratios of camera-to-camera distances
\begin{equation}
    \hat{s}^{t} = \underset{k_1 < k_2}{\text{median}} \; \frac{\| \mathbf{c}^{\text{MA},t}_{k_1} - \mathbf{c}^{\text{MA},t}_{k_2} \|}{\| \mathbf{c}^{t}_{k_1} - \mathbf{c}^{t}_{k_2} \|},
\end{equation}
where $\mathbf{c}^{\text{MA},t}_{k}$ and $\mathbf{c}^{t}_{k}$ indicate the camera centres in the MapAnything world and in the VGGT-$\Omega$ world respectively. Unlike a per-pixel depth-ratio approach, our formula does not divide by focal length, so the scale estimate does not inherit errors in the predicted focals. We ultimately take the final scale factor as the median of per-frame estimates over the whole scene.

\subsection{Multi-view pose and shape aggregation}

\begin{figure*}[t]
  \centering
  \begin{subfigure}[b]{\textwidth}
    \includegraphics[width=\linewidth]{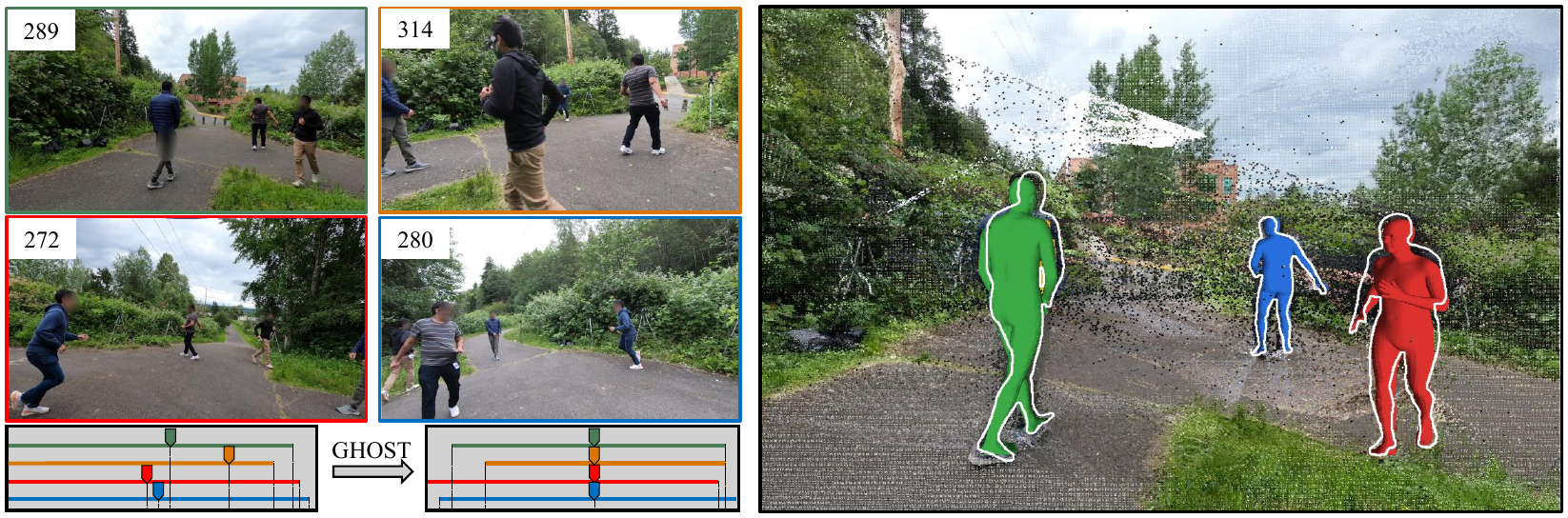}
    \label{fig:a}
  \end{subfigure}
  \par\nointerlineskip
  \begin{subfigure}[b]{\textwidth}
    \includegraphics[width=\linewidth]{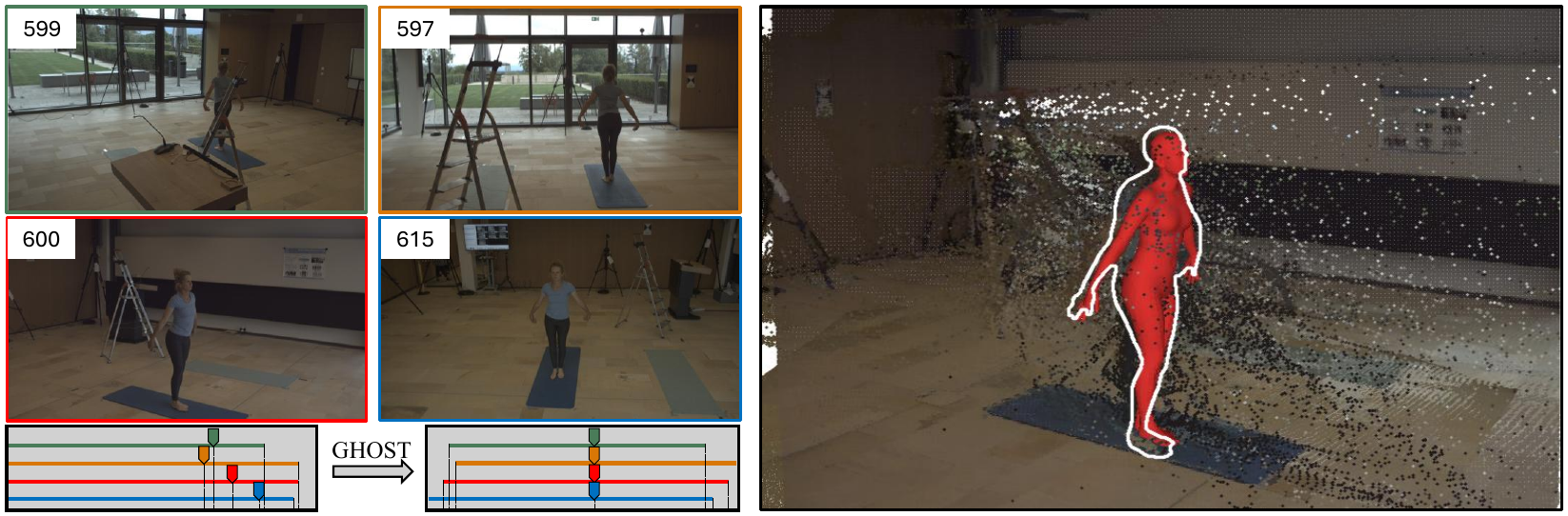}
    \label{fig:b}
  \end{subfigure}
  \caption{\textbf{Qualitative results.} Two scenes from EgoHumans (top) and RICH (bottom). Left: four input views at the same real instant, labelled with their frame index; border colour identifies the camera. Right: the reconstruction, with ground-truth silhouettes in white and scene geometry as a point cloud. The graph below the input views shows on the left the timeline of the unsynchronized videos, with a mark where the frame of interest is located, and on the right the timeline after videos have been synchronized, with the frames aligned.}
\end{figure*}

\label{subsec:aggregation}
\textbf{Pose aggregation.} For every person and frame, we aggregate the per-view rotations into a single pose by taking their geodesic median over the views in which the person is visible, joint by joint. With $R_{p,k,j}^t \in SO(3)$ defined as before, we seek the rotation matrix $R^t_{p,j}$:
\begin{equation}
\label{eq:geomedian}
    R^t_{p,j} = \operatorname*{argmin}_{R \in SO(3)} \sum_{k \in \mathcal{K}_{p}^t} d_\text{geo}(R, R^t_{p,k,j}),
\end{equation}
where $\mathcal{K}^t_{p}$ is the set of cameras in which person $p$ is detected at time $t$ and $d_\text{geo}$ is the same as \Cref{eq:geodesicdist}.
The problem described in \Cref{eq:geomedian} is an instance of single-rotation averaging \cite{Hartley2013RotationA}, and can be solved through Weiszfeld IRLS \cite{5995745} initialized at the chordal mean of rotations. We detail it in the supplementary material (Section 9). Measured directly on the per-view estimates on RICH, before placement, aggregating four views instead of one reduces per-joint error by $17\%$, whereas replacing a plain average with our robust rule accounts for less than $2\%$. The margin is small because much of the per-view error is shared across views rather than independent: aggregation reduces view-to-view variance, but no fusion rule can remove a bias common to every view. This bounds what any aggregation scheme can achieve, and points to the per-view predictor and to placement as the remaining levers.

\noindent\textbf{Shape aggregation.} For computing the final shape coefficients $\beta_p \in \mathbb{R}^{10}$, which are unique for every person across the whole scene, we first average, for every camera in which person $p$ is present, over the frames in which the person is visible, and then average those per-camera estimates over the cameras in which $p$ is visible. This gives every camera equal contribution: shape is constant over time, so frames from the same camera are redundant samples, whereas each camera adds a genuinely different viewpoint.

\begin{figure*}
    \centering
    \includegraphics[width=\linewidth]{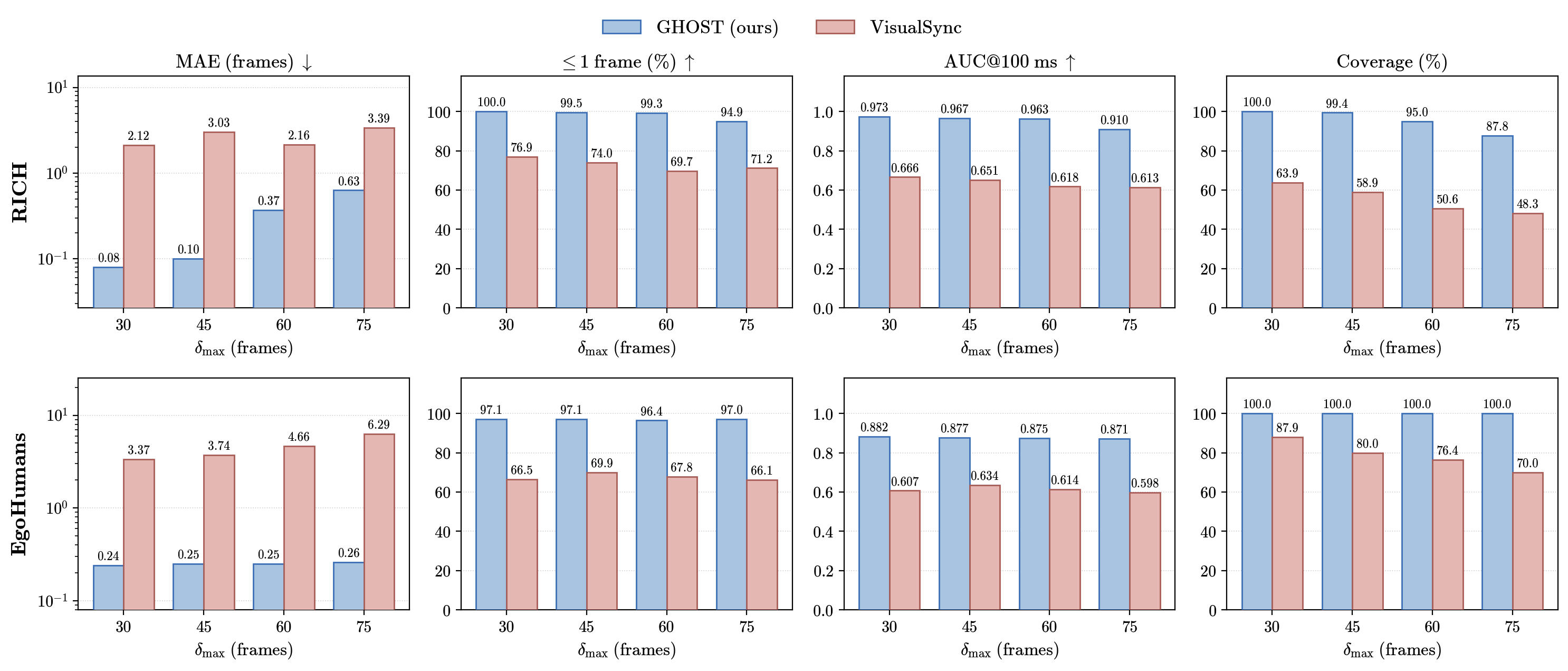}
    \caption{\textbf{Synchronization performance.} We report performance on $18$ RICH training scenes and $14$ EgoHumans scenes. Coverage is the fraction of trials for which each method returned an estimate; all metrics are computed over those trials. AUC is reported at each dataset's own frame rate ($30$ for RICH, $20$ for EgoHumans). VisualSync is given ground-truth cameras and operates on whole images. GHOST recovers offsets with a MAE below one frame at every difficulty level, while VisualSync is less accurate and loses coverage as $\delta_\text{max}$ grows.}
    \label{fig:syncres}
\end{figure*}

\subsection{Body placement in the world}
\label{subsec:placement}
The aggregated pose and the averaged shape fully determine the body's local geometry, but carry no information about placement: we still need the global orientation and root translation in the reference camera's frame.

\noindent\textbf{Landmark triangulation.} We obtain them by triangulating a subset of detected landmarks across views. SAM $3$D Body estimates per-view $2$D keypoints, from which we select $11$ reliable body landmarks (elbows, hips, knees, ankles, wrists, neck), each with a direct SMPL-X correspondence. We triangulate them across views via DLT \cite{10.5555/375372} weighted by the joint confidence and the sine of the angle between each camera pair, to favour cameras with distinct viewpoints. 

\noindent\textbf{Canonical alignment.} We also run SMPL-X forward kinematics with the obtained shape and pose, and with zero global orientation and translation, to obtain a body-centric mesh. Since SAM $3$D Body's $2$D keypoints land on the body surface rather than at the joints' rotation centres, we cannot directly compare them to the canonical joint positions: instead, using a fixed, pre-computed linear regressor over the mesh vertices, we read off the surface position of each of the $11$ MHR$70$ landmarks from this canonical mesh. The mapping is constructed by us, not learned: we compose SAM $3$D Body's keypoint weights with the SMPL-X to MHR barycentric correspondence into a linear vertex regressor. We then perform Procrustes alignment to find the rotation and translation that best align these canonical surface landmarks with their triangulated counterparts; applying this same rotation and translation to the pelvis joint gives our final global orientation and root translation. We finally smooth the root translation with a Savitzky-Golay filter (window $15$, order $2$) to remove triangulation jitter.
\section{Experiments}
\label{sec:experiments}

We evaluate GHOST's ability to synchronize videos and reconstruct humans in a metric-scale world by comparing it to previous work on multi-view reconstruction datasets. For fair comparison, since none of the baselines we compare against handle unsynchronized input, our results on RICH, EgoHumans, and Ego-Exo4D assume videos are already temporally aligned, although on RICH and EgoHumans we additionally report results after applying random offsets to all evaluation scenes; in \Cref{subsec:sync_exp} we evaluate our synchronization stage in isolation.

\subsection{Implementation details}
\label{subsec:impldetails}
For evaluation, we undistort the input images of EgoHumans and Ego-Exo4D, as VGGT-$\Omega$ operates on pinhole images, and resize them for tractability; on RICH we additionally centre-crop to a centred principal point and drop the cameras without ground-truth calibration. Neither change works in our favour: centring discards part of the image, with the risk of hiding a subject, and using fewer views strictly degrades our results (\Cref{tab:robcameras}).  On EgoHumans and Ego-Exo4D, following previous convention \cite{kim2026chromm, DBLP:conf/cvpr/MullerCZYMK25}, we evaluate frame by frame on a specific set of exocentric cameras, without a temporal dimension, choosing only a relevant subset of frames for Ego-Exo4D as per prior protocol \cite{DBLP:conf/cvpr/MullerCZYMK25, kim2026chromm}.\\
Since no benchmark of unsynchronized multi-view human capture with ground-truth temporal alignment exists, we introduce an evaluation protocol on RICH and EgoHumans. As in \cite{Choi_2025_ICCV, lee2025synctrack4dcrossvideomotionalignment, liu2025visualsync}, we apply random offsets relative to the first camera up to a specific $\delta_\text{max}$, fixing the reference camera's offset to $0$, then search for the offset in a range of $[-2\delta_\text{max}, 2\delta_\text{max}]$ as in \cite{DBLP:journals/ral/LeeNN25}. We repeat the experiment $10$ times per scene, with different offsets at each of four difficulty levels ($\delta_\text{max} = 30$, $45$, $60$ and $75$ frames).

\subsection{Experimental setup}
\label{subsec:exp_setup}
\textbf{Evaluation datasets.} We evaluate GHOST on RICH \cite{Huang:CVPR:2022}, EgoHumans \cite{khirodkar2023egohumans4dmultiviewmultihuman}, and Ego-Exo4D \cite{grauman2024egoexo4dunderstandingskilledhuman}. RICH provides in-the-wild videos of one or two people with SMPL-X annotation; EgoHumans and Ego-Exo4D are multi-view benchmarks of real-world activities, with $2$--$4$ people per scene in EgoHumans and a single person in Ego-Exo4D. 
For RICH and EgoHumans, we evaluate on a common skeleton for comparability and map both the prediction and ground-truth to the 24 SMPL body joints through a fixed barycentric mapping; for Ego-Exo4D, whose ground-truth is triangulated COCO keypoints, we directly compare the $17$ COCO joints, obtained through a SMPL-to-COCO regressor. Competitor numbers in \Cref{tab:egores,tab:richres} are taken from the original papers, except WHAM's, which we report as given in \cite{wang2026duomo}.

\noindent \textbf{Evaluation metrics.} We report the Mean Per-Joint Position Error (MPJPE) under different alignments, each isolating a different error source. PA-MPJPE (PA) is computed after fitting a per-person per-frame Procrustes transform and removes global placement, measuring only local pose and shape. On RICH, where scenes are split into $100$-frame sequences as in \cite{shin2024wham, kim2026chromm}, W-MPJPE (W) and WA-MPJPE (WA) fit a Sim$(3)$ on the first two frames and on the whole sequence, respectively, and RTE reports the residual translation error after a rigid SE$(3)$ alignment as a percentage of total displacement. On EgoHumans and Ego-Exo4D, evaluated frame by frame, W-MPJPE$^\dagger$ fits a rigid SE$(3)$ on a single frame, while GA-MPJPE (GA) fits a per-frame Sim$(3)$ over all people and reflects their relative arrangement.

\noindent For synchronization, we report mean absolute error in frames (MAE), the fraction of estimates within one frame error, and the area under the accuracy-threshold curve (AUC) at $100$ ms, computed at each dataset's frame rate. We report a more extensive evaluation in supplementary material (Section 7).

\subsection{Synchronization experiments}
\label{subsec:sync_exp}
\textbf{Setup. } We first evaluate the temporal alignment method of \Cref{subsec:sync} in isolation. As no dataset of unsynchronized multi-view human capture with ground-truth temporal alignment exists, we evaluate on $18$ scenes from the RICH training split (as the algorithm requires no training) and on $14$ scenes from EgoHumans. The scene list is in the supplementary material (Section 8). We employ both GHOST and VisualSync \cite{liu2025visualsync} to recover the applied offsets. We did not compare to \cite{Choi_2025_ICCV} as no implementation has been released, nor to \cite{javia2023posesyncrobustposebased, 10.1145/3503161.3547766} as they only align video pairs. Results are reported in \Cref{fig:syncres}.

\noindent\textbf{Results.} On RICH, GHOST recovers the correct offset almost exactly at every difficulty level, with MAE below 0.4 frames up to $\delta_\text{max} = 60$ and over $99\%$ of per-camera estimates within a single frame; at the hardest setting it still recovers more than $94\%$ within one frame. VisualSync, despite being given ground-truth cameras, stays above $2$ frames of MAE throughout and returns an estimate for half to two thirds of the trials. On EgoHumans, GHOST's mean error remains below one frame at all difficulty levels with more than $96\%$ of trials within one frame and full coverage, while VisualSync is worse at every level and degrades with $\delta_\text{max}$.

\subsection{Evaluation on RICH}
\label{subsec:richexp}
\begin{table}[t]
\caption{\textbf{Quantitative performance on RICH.} Metrics reported in millimetres; RTE is a percentage at the precision given by each source.  We indicate in \textbf{bold} the best performance and \underline{underline} the second best. GHOST (desync) numbers are obtained by applying random offsets to the scenes ($\delta_\text{max}=75$) and running synchronization before geometry estimation and placement and are excluded from the best/second-best ranking. GHOST outperforms competitors on the reported metrics, and even when offsets are applied beats state-of-the-art competitors.}
\vspace{-10pt}
\label{tab:richres}
\begin{center}
\small
\setlength{\tabcolsep}{5.5pt}
\begin{tabular}{llcccc}
\toprule
\textbf{Method} & \textbf{Input} &\textbf{PA} $\downarrow$ & \textbf{WA} $\downarrow$ & \textbf{W} $\downarrow$ & \textbf{RTE} $\downarrow$ \\ 
\midrule
WHAM        & Mono  & 44.3              & 108.4              & 196.1             & 4.5            \\ 
Human3R     & Mono  & --                 & 110.0             & 184.9             & 3.3            \\
UniSH       & Mono & --                 & 118.1             & 183.2             & 4.8            \\
DuoMo       & Mono  & \underline{35.0}  & 53.5              & 80.4              & \underline{1.3} \\
CHROMM      & Multi & --                 & \underline{53.1}  & \underline{79.0}  & 1.4            \\
\midrule
GHOST (ours)& Multi & \textbf{25.4}     & \textbf{46.8}     & \textbf{66.9}     & \textbf{0.98}   \\ 
GHOST (desync) & Multi & 26.9           & 48.0              & 71.6              & 1.12            \\
\bottomrule
\end{tabular}
\end{center}
\vspace{-10pt}
\end{table}
\textbf{Baselines. } We evaluate GHOST's pose and placement accuracy on RICH, comparing against recent monocular feed-forward methods WHAM \cite{shin2024wham}, Human3R \cite{chen2026human3r}, DuoMo \cite{wang2026duomo}, UniSH \cite{li2026unish}, and the closest feed-forward multi-view competitor CHROMM \cite{kim2026chromm}. Results are reported in \Cref{tab:richres}. In the last row, we report the metrics obtained after applying random offsets ($\delta_\text{max}=75$) and running the synchronization step before our pipeline.

\noindent \textbf{Results.} GHOST achieves the best result on every metric for which competitor numbers are available, outperforming the best multi-view competitor CHROMM on W-MPJPE, WA-MPJPE, and RTE, and the best monocular competitor, DuoMo, on PA-MPJPE. The gap is largest in PA-MPJPE and RTE, two metrics that directly expose local pose accuracy and global translation drift respectively. Even when temporal offsets are applied  with the same protocol as \Cref{subsec:sync_exp}, GHOST achieves state-of-the-art performance, owing to the small synchronization errors (MAE $0.09$ frames on the $52$-scene test split). We report $\delta_\text{max}=75$; since synchronization error is very small at all difficulty levels and on all datasets (\Cref{fig:syncres}), the other settings would leave the downstream reconstruction essentially unchanged.

\subsection{Evaluation on EgoHumans and Ego-Exo4D}
\label{subsec:egoexp}

\begin{table}[t]
\caption{\textbf{Quantitative performance on EgoHumans and Ego-Exo4D.} Metrics are reported in metres. We indicate in \textbf{bold} the best performance and \underline{underline} the second best. Results of methods  with $^{*}$ are reported after per-scene optimization. GHOST (desync) numbers are obtained after applying offsets ($\delta_\text{max}=75)$ and synchronizing videos before our pipeline and are excluded from the best/second-best ranking. GHOST outperforms competitors on pose reconstruction, while achieving closely comparable single-frame world placement performance.}
\vspace{-10pt}
\label{tab:egores}
\begin{center}
\small
\setlength{\tabcolsep}{6pt}
\begin{tabular}{lccccc}
\toprule
& \multicolumn{3}{c}{\textbf{EgoHumans}} & \multicolumn{2}{c}{\textbf{Ego-Exo4D}} \\
\textbf{Method} & \textbf{W\textdagger} $\downarrow$ & \textbf{GA} $\downarrow$ & \textbf{PA} $\downarrow$ & \textbf{W\textdagger} $\downarrow$ & \textbf{PA} $\downarrow$ \\
\midrule
HSfM (init)   & 4.28             & 0.51             & 0.06             & 5.80             & 0.08          \\
HSfM$^{*}$    & 1.04             & 0.21             & \underline{0.05} & 0.50             & 0.07          \\
HAMSt3R       & 3.80             & 0.42             & 0.14             & 0.51             & 0.09          \\
CHROMM        & \textbf{0.51}    & \underline{0.15} & \underline{0.05} & \textbf{0.26}    & \underline{0.06} \\
\midrule
GHOST (ours)  & \underline{0.59} & \textbf{0.12}    & \textbf{0.03}    & \underline{0.29} & \textbf{0.05} \\
GHOST (desync) &  0.63 & 0.13 & 0.03 & -- & -- \\
\bottomrule
\end{tabular}
\end{center}
\vspace{-10pt}
\end{table}

\textbf{Baselines.} We additionally evaluate GHOST on EgoHumans and Ego-Exo4D. We compare to CHROMM \cite{kim2026chromm}, HSfM \cite{DBLP:conf/cvpr/MullerCZYMK25} before and after their optimization cycle, and HAMSt3R \cite{rojas2025hamst3rhumanawaremultiviewstereo}.  Results are reported in \Cref{tab:egores}. In the last row, we report the metrics obtained after applying random offsets ($\delta_\text{max}=75$) on EgoHumans and running the synchronization step before our pipeline. We did not run this last experiment on Ego-Exo4D since we only evaluate on a subset of frames.

\noindent\textbf{Results.} On EgoHumans, GHOST achieves the best PA-MPJPE and GA-MPJPE by a clear margin, including over HSfM's fully optimized output, despite GHOST requiring no per-scene optimization. This indicates that the relative arrangement of people and their pose are recovered more faithfully than by competitors. GHOST also achieves the best PA-MPJPE on Ego-Exo4D, ahead of CHROMM, the strongest competitor on that benchmark. On W-MPJPE$^\dagger$, GHOST is close behind CHROMM; a per-component breakdown, see supplementary material (Section 11), shows that this residual gap is dominated by camera pose estimation on EgoHumans, but by scale estimation on Ego-Exo4D. Even when temporal offsets are applied, EgoHumans performance remains consistent, again owing to the small synchronization error (MAE $0.95$ frames across all of EgoHumans, carried by a few difficult scenes and with $97.1\%$ of the trials within one frame).

\subsection{Analysis}
\label{subsec:ablation}

\begin{table}[t]
\caption{\textbf{Error breakdown on RICH.} We replace one component at a time with its ground-truth value. Metrics in millimetres except RTE, which is reported as a \%. A dash in the Scale column indicates that no scale factor is needed, since ground-truth calibration is already metric. Camera pose is the dominant error source: substituting ground-truth cameras reduces world-frame error by about a third, while ground-truth scale barely changes it. The $26.5$ mm floor is due to keypoint detection and placement.}
\vspace{-10pt}
\label{tab:AblationError}
\begin{center}
\small
\setlength{\tabcolsep}{5pt}
\begin{tabular}{lllcccc}
\toprule
\thead{Cameras} & \thead{Scale} &\thead{Pose \& \\ shape} & \thead{PA} $\downarrow$ & \thead{WA} $\downarrow$ & \textbf{W} $\downarrow$ & \textbf{RTE} $\downarrow$ \\ 
\midrule
pred & pred & pred & 25.4 & 46.8 & 66.9 & 0.98 \\
pred & GT   & pred & 25.4 & 46.4 & 66.0 & 0.89 \\
GT   & --   & pred & 25.4 & 31.3 & 41.9 & 0.48 \\
GT   & --   & GT   & 0.0 & 13.5 & 26.5 & 0.41 \\
\bottomrule
\end{tabular}
\end{center}
\vspace{-20pt}
\end{table}

\begin{table}[t]
\caption{\textbf{Performance at a varying number of views.} We report the same metrics as in \Cref{tab:richres} on the RICH test set using an increasing number of input views. Metrics in millimetres except RTE, which is reported as a \%. Performance improves monotonically with the number of views, as we average more input views and triangulate landmarks from more views.}
\vspace{-10pt}
\label{tab:robcameras}
\begin{center}
\small
\setlength{\tabcolsep}{12pt}
\begin{tabular}{lcccc}
\toprule
\textbf{\# of views} &\textbf{PA} $\downarrow$ & \textbf{WA} $\downarrow$ & \textbf{W} $\downarrow$ & \textbf{RTE} $\downarrow$\\ 
\midrule
2  & 27.6     & 65.2  & 98.1 & 1.75 \\ 
3  & 26.4     & 51.2  & 74.7 & 1.30 \\
4  & 25.4     & 46.8  & 66.9 & 0.98 \\
\bottomrule
\end{tabular}
\end{center}
\vspace{-20pt}
\end{table}

\textbf{Error breakdown.} We isolate the individual sources of error by substituting one component at a time with its ground-truth value. The true scale is computed as in \Cref{subsec:geometry} but using ground-truth cameras. Results are reported in \Cref{tab:AblationError}. The last row isolates the error due to keypoints and placement. On RICH, ground-truth cameras bring the global placement metrics down considerably, while ground-truth scale barely moves them, identifying better camera poses as the primary limiting factor, together with more precise keypoint detection and placement, which leave a $26.5$ mm residual. We repeat the same ablation on EgoHumans and Ego-Exo4D in the supplementary material (Section 11).

\noindent \textbf{Performance at varying number of views.} We repeat the RICH evaluation using only the first two and three available views (\Cref{tab:robcameras}). Performance improves monotonically with the number of views: PA-MPJPE falls from $27.6$ to $25.4$ mm as aggregation averages over more cameras, reducing the aggregation variance, and world placement improves from $98.1$ to $66.9$ mm as each landmark is triangulated from more viewpoints. 
\section{Conclusion and limitations}
\label{sec:conclusion}
We presented GHOST, a feed-forward pipeline for multi-view human reconstruction from unsynchronized videos. GHOST composes a handful of frozen, off-the-shelf models with deterministic geometric aggregation; we further introduce a temporal synchronization stage based on cross-view joint rotation matching. In addition, our ablations show that camera pose and body placement are the dominant sources of error on RICH, pointing to better multi-view camera estimation and better keypoint detection as the most promising directions for future improvement. 

\noindent \textbf{Limitations.} GHOST assumes cross-view person identity is known, as in \cite{DBLP:conf/cvpr/MullerCZYMK25, Choi_2025_ICCV}. Resolving it in our setting is harder than in the synchronized setting addressed by \cite{kim2026chromm, DBLP:journals/corr/abs-2602-23951, DBLP:conf/bmvc/XuK22, DBLP:journals/corr/abs-2312-01561}: re-identification must run before both synchronization and camera estimation, so neither geometric nor temporal cues are available, leaving only fragile appearance features. We leave a re-identification method suited to this regime as an open problem. GHOST further anchors the world frame to the first camera, so the reference view is assumed static; all other views may move, since cameras are estimated at every frame. This extension is left to future work.

{
    \small
    \bibliographystyle{ieeenat_fullname}
    \bibliography{main}
}

\clearpage
\setcounter{page}{1}
\maketitlesupplementary

\noindent The supplementary material includes further details about methodologies and algorithms mentioned in the paper. We describe, in order, the synchronization algorithm (\Cref{app:sync}), an extensive evaluation of synchronization experiments (\Cref{app:extsyncres}), the scenes used for synchronization experiments (\Cref{app:sync_scenes}), the IRLS algorithm used for computing the geodesic median (\Cref{app:irls}), ablation studies on the synchronization algorithm (\Cref{app:sync_ablation}), additional ablation studies on Ego-Exo4D and EgoHumans (\Cref{app:additional_ablations}) and analysis of the runtime (\Cref{app:runtime}).

\section{Synchronization algorithm}
\label{app:sync}

\begin{algorithm*}[b]
\caption{Pairwise offset estimation --- complexity per pair $\mathcal{O}(P \cdot T^2 \cdot |J_\text{sync}|)$}
\label{alg:pairwise}
\begin{algorithmic}[1]
\Require Videos $V_{k_1}, V_{k_2}$ of length $T_{k_1}, T_{k_2}$, let $T = \max\{T_{k_1}, T_{k_2}\}$; axis-angle poses $\mathbf{a}_{p,k,j}^{t}$ and confidences $w_{p,k,j}^{t}$ for $p=1,\dots,P$, $k \in \{k_1,k_2\}$, $j\in J_{\text{sync}}$; constants $\epsilon$, $\eta$, $\omega$
\Ensure Pairwise offset $\delta^{k_1,k_2}$
\For{$p = 1$ to $P$}
    \For{$m = 1$ to $T_{k_1}$}
        \For{$n = 1$ to $T_{k_2}$}
            \State $R_{p,k_1,j}^{m} \gets \exp\left(\mathbf{a}_{p,k_1,j}^{m}\right)$ for every $j$ \Comment{axis-angle $\to$ $SO(3)$}
            \State $R_{p,k_2,j}^{n} \gets \exp\left(\mathbf{a}_{p,k_2,j}^{n}\right)$ for every $j$
            \State $W \gets \sum_{j \in J_{\text{sync}}} w_{p,k_1,j}^{m} \cdot w_{p,k_2,j}^{n}$
            \If{$W \ge \eta$}
                \State $S \gets \sum_{j\in J_{\text{sync}}} w_{p,k_1,j}^{m} \cdot w_{p,k_2,j}^{n} \cdot d_{\text{geo}}\!\left(R_{p,k_1,j}^{m}, R_{p,k_2,j}^{n}\right)$
                \State $C_p(m,n) \gets \left(\dfrac{S}{W+\epsilon}\right)^{2}$
            \Else
                \State $C_p(m,n) \gets \infty$
            \EndIf
        \EndFor
    \EndFor
\EndFor
\For{$\delta = -(T_{k_1}-1)$ to $T_{k_2}-1$}
    \State $\mathcal{P}_\delta \gets \{\, p : |\{(m,n) : n - m = \delta,\ p \text{ tracked in both}, C_p(m,n) < \infty\}| \ge \omega \,\}$
    \If{$\mathcal{P}_\delta = \emptyset$}
        \State $S_\delta \gets \infty$
    \Else
        \For{$p \in \mathcal{P}_\delta$}
            \State $s_{\delta,p} \gets \operatorname{median}\left\{ C_p(m,n) : n - m = \delta, C_p(m,n) < \infty \right\}$
        \EndFor
    \State $S_\delta \gets \frac{1}{|\mathcal{P}_\delta|}\sum_{p\in \mathcal{P}_\delta} s_{\delta,p}$
    \EndIf
\EndFor
\State $\delta^{k_1,k_2} \gets \arg\min_\delta S_\delta$
\State \Return $\delta^{k_1,k_2}$
\end{algorithmic}
\end{algorithm*}

\begin{algorithm*}[t]
\caption{Global temporal alignment --- complexity $\mathcal{O}(K^3)$}
\label{alg:global}
\begin{algorithmic}[1]
\Require Pairwise offsets $\delta^{k_1,k_2}$ for every $k_1 < k_2$, obtained from \Cref{alg:pairwise}
\Ensure Offsets $t_1, \dots, t_K$, with $t_1 = 0$
\For{every pair $(k_1,k_2)$ with $k_1 < k_2$}
    \State $\text{res}^{k_1,k_2} \gets \dfrac{1}{K-2}\displaystyle\sum_{k_3 \ne k_1,k_2} \left| \delta^{k_1,k_2} + \delta^{k_2,k_3} - \delta^{k_1,k_3} \right|$
    \State $\tau^{k_1,k_2} \gets \dfrac{1}{1+\text{res}^{k_1,k_2}}$
\EndFor
\State Build $\mathbf{A} \in \mathbb{R}^{\mathcal{N}\times(K-1)}$: row for pair $(k_1,k_2)$ has $+1$ in column $k_2-1$, $-1$ in column $k_1-1$ (omitted if $k_1=1$)
\State Build $\boldsymbol{\delta} \in \mathbb{R}^{\mathcal{N}}$: stack of every $\delta^{k_1,k_2}$, same row order as $\mathbf{A}$
\State Build $\mathbf{W} \in \mathbb{R}^{\mathcal{N}\times\mathcal{N}}$: diagonal matrix of the $\tau^{k_1,k_2}$ weights, same order
\State $\mathbf{t} \gets \left(\mathbf{A}^\top \mathbf{W} \mathbf{A}\right)^{-1} \mathbf{A}^\top \mathbf{W} \boldsymbol{\delta}$ \Comment{$\mathbf{t} = (t_2,\dots,t_K)$}
\State $t_1 \gets 0$
\If{$\min(t_1,\dots,t_K) < 0$}
    \State $t_k \gets t_k - \min(t_1,\dots,t_K)$ for every $k$ \Comment{shift to a common non-negative timeline}
\EndIf
\State \Return $t_1, \dots, t_K$
\end{algorithmic}
\end{algorithm*}

\begin{table*}[t]
\centering
\caption{\textbf{Extensive synchronization performance.} We report additional metrics together with the ones presented in Section 4.3. Mean $\Delta$, reported in frames, is the average offset between any pair of videos, over the trials each method returned; we also report MedAE, AUC$@500$ ms and fraction of estimates within $2$ frames. GHOST recovers offsets with a median error no larger than $0.04$ frames at all difficulty levels, while VisualSync is less accurate and loses coverage as $\delta_\text{max}$ grows.}
\label{tab:syncres}
\small
\setlength{\tabcolsep}{5pt}
\begin{NiceTabular}{clccccccccc}
\toprule
& \thead{Method} & \thead{$\delta_\text{max}$} & \thead{Mean $\Delta$} & \thead{MAE $\downarrow$} & \thead{MedAE $\downarrow$} & \thead{$\le$ 1 fr $\uparrow$} & \thead{$\le$ 2 fr $\uparrow$} & \thead{AUC@100 ms $\uparrow$} & \thead{AUC@500 ms $\uparrow$} & \thead{Coverage}\\
\midrule
\multirow{8}{*}{\rotatebox[origin=c]{90}{\textbf{RICH}}} & \multirow{4}{*}{VisualSync}   & 30 & 18.81 &  2.12 & 0.20  & 76.9\% & 85.6\%  & 0.666 & 0.864 & 63.9\%\\
                             & & 45 & 27.91 & 3.03 & 0.24  & 74.0\% & 85.3\%  & 0.651 & 0.848 & 58.9\%
                              \\
                             & & 60 & 36.06 & 2.16 & 0.32 & 69.7\% & 83.9\%  & 0.618 & 0.843 & 50.6\%\\
                             & & 75 & 45.20 & 3.39 & 0.37 & 71.2\% & 84.2\% & 0.613 & 0.833 & 48.3\%\\
\cmidrule(lr){2-11}
& \multirow{4}{*}{\makecell[l]{GHOST\\(ours)}} & 30 & 19.21 & 0.08 & 0.00  & 100.0\% & 100.0\% & 0.973 & 0.995 & 100.0\%\\ 
                               & & 45 & 28.61 & 0.10  & 0.00  & 99.5\% & 99.9\%  & 0.967 & 0.993 & 99.4\%\\
                              & & 60 & 37.69 & 0.37  & 0.00  & 99.3\% & 99.3\% & 0.963 & 0.987 & 95.0\%\\
                              & & 75 & 46.54 & 0.63  & 0.04  & 94.9\%& 95.3\% & 0.910 & 0.969 & 87.8\%\\
\midrule
\multirow{8}{*}{\rotatebox[origin=c]{90}{\textbf{EgoHumans}}} & \multirow{4}{*}{VisualSync}   
                               & 30 & 17.69 & 3.37 & 0.50 & 66.5\% & 75.8\% & 0.607 & 0.787 & 87.9\%\\
                             & & 45 & 25.86 & 3.74 & 0.44 & 69.9\% & 78.8\% & 0.634 & 0.801 & 80.0\%  \\
                             & & 60 & 33.81 & 4.66 & 0.50 & 67.8\% & 76.6\% & 0.614 & 0.779 & 76.4\%\\
                             & & 75 & 43.05 & 6.29 & 0.50 & 66.1\% & 74.7\% & 0.598 & 0.757 & 70.0\%\\
\cmidrule(lr){2-11}
& \multirow{4}{*}{\makecell[l]{GHOST\\(ours)}} & 30 & 17.54 & 0.24 & 0.00 & 97.1\% & 100.0\%  & 0.882  & 0.976 & 100.0\% \\
& & 45 & 26.23 & 0.25 & 0.00 & 97.1\% & 100.0\%  & 0.877  & 0.975 & 100.0\% \\
& & 60 & 34.87 & 0.25 & 0.00 & 96.4\% & 100.0\%  & 0.875  & 0.975 & 100.0\%\\
& & 75 & 43.52 & 0.26 & 0.00 & 97.0\% & 100.0\%  & 0.871  & 0.974 & 100.0\%\\
\bottomrule
\end{NiceTabular}
\end{table*}

This section gives the full procedure of Section 3.3 as pseudocode: \Cref{alg:pairwise} computes the pairwise offset $\delta^{k_1,k_2}$ between a single pair of videos, and \Cref{alg:global} combines all $\mathcal{N}=\binom{K}{2}$ pairwise offsets into the global offsets $t_1,\dots,t_K$. \\
We set $\eta=10^{-4}$, $\epsilon =10^{-8}$ and $\omega=100$.
Once all pairwise estimates have been computed, we can formulate the problem as a least-squares problem through the loss detailed in Equation 7. This loss is linear in the unknowns $t_2, \dots, t_K$ ($t_1=0$ is fixed). Writing $\mathbf{t} = [t_2, \dots, t_K]^\top \in \mathbb{R}^{K-1}$, we can express every term $t_{k_2} - t_{k_1}$ as $\mathbf{a}^\top_{k_1, k_2} \mathbf{t}$ where $\mathbf{a}_{k_1,k_2} \in \mathbb{R}^{K-1}$ is the row vector with $+1$ in position $k_2-1$ and $-1$ in position $k_1-1$ (omitted if $k_1=1$), zero elsewhere. Stacking one such row per pair $(k_1,k_2)$ gives the matrix $\mathbf{A} \in \mathbb{R}^{\mathcal{N} \times (K-1)}$, while stacking the corresponding $\delta^{k_1,k_2}$ and weights $\tau^{k_1,k_2}$ gives $\bm{\delta} \in \mathbb{R}^\mathcal{N}$ and $\mathbf{W} \in \mathbb{R}^{\mathcal{N} \times \mathcal{N}}$. The loss then reads as:
\begin{equation}
    \mathcal{L}(\mathbf{t}) = \| \mathbf{W}^{\frac{1}{2}}(\mathbf{A}\mathbf{t} - \bm{\delta}) \|^2,
\end{equation}
a standard weighted least-squares problem. Setting its gradient to zero gives the normal equations
\begin{equation}
    \mathbf{A}^\top\mathbf{W}\mathbf{A}\mathbf{t} = \mathbf{A}^\top\mathbf{W}\bm{\delta}
\end{equation}
solved by
\begin{equation}
    \mathbf{t} = (\mathbf{A}^\top\mathbf{W}\mathbf{A})^{-1}\mathbf{A}^\top\mathbf{W}\bm{\delta}
\end{equation}
whenever $\mathbf{A}^\top \mathbf{W} \mathbf{A}$ is invertible, which holds as long as the pairwise offset graph is connected.

\section{Extensive synchronization results}
\label{app:extsyncres}

We report the extensive evaluation of the experiment described in Section 4.3, run on the $18$ scenes from RICH and on the $14$ from EgoHumans. Alongside the metrics mentioned in Section 4.2, we report the Median Absolute Error (MedAE), the fraction of trials within $2$ frames, the area under the accuracy-threshold curve at $500$ ms, and the mean offset between any pair of videos (Mean $\Delta$). As before, metrics are computed only on the trials for which a method returned an estimate. Results are in \Cref{tab:syncres}.

\noindent \textbf{Results.} GHOST outperforms VisualSync on both datasets at all difficulty levels. In particular, GHOST's MedAE is consistently $0.00$ on EgoHumans and on RICH up to $\delta_\text{max} = 60$, rising only to $0.04$ at the hardest level. The same pattern is preserved also in the AUC$@500$ ms, where GHOST consistently stays around $0.970$.

\section{Synchronization scenes}
\label{app:sync_scenes}
\textbf{RICH.} The $18$ RICH train set scenes used for the synchronization experiment of Section 4.3 are: 
\begin{itemize}
    \item \texttt{BBQ\_001\_guitar},
    \item \texttt{BBQ\_001\_juggle}, 
    \item \texttt{ParkingLot1\_002\_burpee3},
    \item \texttt{ParkingLot1\_002\_overfence1},
    \item \texttt{ParkingLot1\_002\_overfence2},
    \item \texttt{ParkingLot1\_002\_pushup1},
    \item \texttt{ParkingLot1\_002\_stretching1},
    \item \texttt{ParkingLot1\_004\_burpeejump1},
    \item \texttt{ParkingLot1\_005\_overfence1},
    \item \texttt{ParkingLot2\_008\_pushup1},
    \item \texttt{ParkingLot2\_008\_overfence1},
    \item \texttt{ParkingLot2\_014\_pushup2},
    \item \texttt{ParkingLot1\_005\_burpeejump2},
    \item \texttt{ParkingLot2\_008\_burpeejump1},
    \item \texttt{ParkingLot2\_014\_burpeejump1},
    \item \texttt{ParkingLot2\_015\_overfence1},
    \item \texttt{ParkingLot2\_016\_stretching1},
    \item \texttt{Pavallion\_003\_plankjack}.
\end{itemize}
We generate the random offsets through the function \texttt{numpy.random.default\_rng(42).integers}. RICH provides only one or two annotated subjects per video, so we only use them for synchronization experiments on GHOST, whereas VisualSync works on whole images.

\noindent \textbf{EgoHumans.} The $14$ EgoHumans scenes used for the synchronization experiment of Section 4.3 are:
\begin{itemize}
    \item \texttt{01\_tagging/007\_tagging},
    \item \texttt{01\_tagging/011\_tagging},
    \item \texttt{02\_lego/001\_legoassemble},
    \item \texttt{02\_lego/003\_legoassemble},
    \item \texttt{03\_fencing/005\_fencing},
    \item \texttt{03\_fencing/006\_fencing},
    \item \texttt{04\_basketball/001\_basketball},
    \item \texttt{04\_basketball/011\_basketball},
    \item \texttt{05\_volleyball/004\_volleyball},
    \item \texttt{05\_volleyball/011\_volleyball},
    \item \texttt{06\_badminton/022\_badminton},
    \item \texttt{06\_badminton/031\_badminton},
    \item \texttt{07\_tennis/007\_tennis},
    \item \texttt{07\_tennis/012\_tennis}.
\end{itemize}
All of the above scenes feature $2$ to $4$ annotated humans, whose body parameters were used as a signal for synchronization. The offsets are again generated randomly through \texttt{numpy.random.default\_rng(42).integers}.

\begin{table*}[t]
\caption{\textbf{Camera characteristics of the three evaluation datasets.}
Distances in metres, angles in degrees. Subject distance and pair angle are reported as mean $\pm$ standard deviation over all annotated frames. RICH images are centre-cropped and EgoHumans and Ego-Exo4D undistorted, as described in Section 4.1. All images have been resized so that the longer side is at most $840$ px for RICH and $1440$ px for Ego-Exo4D and EgoHumans. Ego-Exo4D's cameras are the closest to the subject and have the widest field of view of the three datasets, the regime in which our baseline-ratio scale estimate is least accurate.}
\label{tab:DatasetCameras}
\begin{center}
\small
\setlength{\tabcolsep}{4pt}
\begin{tabular}{lccc}
\toprule
 & \textbf{RICH (test)} & \textbf{EgoHumans} & \textbf{Ego-Exo4D} \\
\midrule
Scenes                      & 52 & 132 & 182 \\
Camera model                & \makecell{static, pinhole\\(zero distortion)} & \makecell{static exo GoPro\\(OpenCV fisheye)} & \makecell{static exo GoPro\\(Kannala--Brandt K3)} \\
Native resolution           & $4112\times3008$ & $3840\times2160$ & $3840\times2160$ \\
FOV (H / V / D)             & 58.7 / 44.8 / 71.4 & 112.6 / 65.5 / 128.0 & 117.1 / 68.4 / 132.4 \\
Avg.\ subject distance      & $5.37 \pm 2.14$ & $8.11 \pm 4.14$ & $2.93 \pm 1.67$ \\
Mean camera pair angle      & $94.8 \pm 13.0$ & $103.4 \pm 11.7$ & $94.7 \pm 12.5$ \\
Widest camera pair          & 143.1 & 159.7 & 145.0 \\
Views per subject-frame     & 3.83 & 3.90 & 4.46 \\
Cameras / unique intrinsics & 199 / 20 & 400 / 25 & 812 / 152 \\
Principal point             & off-centre (1.98\% of $W$) & centred & centred \\
\bottomrule
\end{tabular}
\end{center}
\end{table*}

\section{Computing the geodesic median}
\label{app:irls}
We aggregate the per-view rotations into a single
pose independently for every frame, person and joint. Let $R^t_{p,k,j} \in SO(3)$
be the rotation of joint $j$ of person $p$ estimated in camera $k$ at frame $t$,
and $\mathcal{K}^t_p$ the set of cameras in which $p$ is detected. We take the
geodesic median
\begin{equation}
\label{eq:geomedian-app}
    R^t_{p,j} = \operatorname*{argmin}_{R \in SO(3)}
    \sum_{k \in \mathcal{K}_{p}^t} d_{\text{geo}}\!\left(R, R^t_{p,k,j}\right),
\end{equation}
with $d_\text{geo}$ the angular distance of Equation 2. We
minimize a sum of distances rather than of squared distances because its
influence function is bounded: a single badly-wrong view displaces the estimate
by a bounded amount instead of dragging it in proportion to its error.

\noindent\textbf{Iterative solver.} Unlike its squared counterpart, \Cref{eq:geomedian-app} admits no closed-form
solution, and we approximate it with Weiszfeld/IRLS \citep{5995745}. 
Starting from the unweighted chordal mean of the per-view
rotations, we repeatedly reweight each view by the inverse of its current
distance to the estimate and recompute the weighted chordal mean. Dropping the
$(t,p,j)$ indices, each iteration is:
\begin{align}
    \theta^{(i)}_k &= d_\text{geo}\!\left(\bar{R}^{(i)}, R_k\right), \\
    \alpha^{(i)}_k &= \left(\theta^{(i)}_k + \mu\right)^{-1}, \\
    \bar{R}^{(i+1)} &= \Pi\!\left(\frac{\sum_k \alpha^{(i)}_k R_k}{\sum_k \alpha^{(i)}_k}\right);
\end{align}
where $\Pi(M) = U\operatorname{diag}(1,1,\det(UV^\top))V^\top$ is the
orthogonal Procrustes projection onto $SO(3)$, computed from the SVD
$M = U\Sigma V^\top$.
We run five iterations, with $\mu = 10^{-3}$~rad guarding
the Weiszfeld singularity at $\theta_k = 0$. The inverse-distance weighting is
what separates this from a plain mean: views that currently sit far from the
estimate are progressively down-weighted, so their influence stops growing with
their error. The estimator is training-free and has no learned
parameters; every $(t,p,j)$ is solved in parallel as a batch of $3\times3$ SVDs,
at negligible cost.

\section{Synchronization ablations}
\label{app:sync_ablation}

\begin{table}[t]
\caption{\textbf{Synchronization ablations.} We report the metrics of \Cref{app:extsyncres} at the highest difficulty level ($\delta_\text{max}=75$), replacing one component of the synchronization algorithm at a time. Coverage is unaffected by these variants ($87.8\%$ on RICH, $100\%$ on EgoHumans). No variant improves on both datasets: the mean diagonal is stronger on RICH and the greedy solver on EgoHumans, each losing on the other. Our configuration stays at $94.9\%$ and $97.0\%$ of estimates within one frame on the two, while almost every alternative falls below $94\%$ on at least one, except for the Body joints only, which still does not beat GHOST.}
\label{tab:syncabl}
\begin{center}
\small
\setlength{\tabcolsep}{3pt}
\begin{NiceTabular}{clcccc}
\toprule
& \thead{Variant} & \thead{MAE $\downarrow$} & \thead{MedAE $\downarrow$} & \thead{$\le$ 1 fr $\uparrow$} & \thead{$\le$ 2 fr $\uparrow$} \\
\midrule
\multirow{6}{*}{\rotatebox[origin=c]{90}{\scriptsize\textbf{RICH}}} & Full & 0.63 & 0.04 & 94.9\% & 95.3\%  \\
                            & Root-relative    & 1.04 & 0.00 & 89.4\% & 90.6\%\\
                            & Mean diagonal    & 0.35 & 0.00 & 95.2\% & 95.7\%\\
                            & Uniform weights  & 0.92 & 0.00 & 93.6\% & 95.0\%\\
                            & Greedy approach  & 0.89 & 0.00 & 92.5\% & 95.8\%\\
                            & Body joints only & 0.65 & 0.00 & 94.9\% & 95.2\%\\
                            
\midrule
\multirow{6}{*}{\rotatebox[origin=c]{90}{\scriptsize\textbf{EgoHumans}}} & Full & 0.26 & 0.00 & 97.0\% & 100.0\%   \\
                            & Root-relative    & 0.24 & 0.00 & 95.4\% & 100.0\%\\
                            & Mean diagonal    & 0.27 & 0.00 & 92.1\% & 100.0\%\\
                            & Uniform weights  & 0.26 & 0.00 & 97.0\% & 100.0\%\\
                            & Greedy approach  & 0.18 & 0.00 & 99.5\% & 100.0\%\\
                            & Body joints only & 0.26 & 0.00 & 94.8\% & 100.0\%\\
\bottomrule
\end{NiceTabular}
\end{center}
\end{table}

We investigate the robustness of our synchronization algorithm through some ablation studies. We replace, one at a time, components of the synchronization algorithm with a counterpart and analyse the performance in the same experimental setup described in Section 4.3. Particularly, we evaluate performance using root-relative joint positions instead of rotations (Root-relative), taking the mean of the cost matrix diagonal instead of the median (Mean diagonal), using uniform weights instead of cycle-consistency weights (Uniform weights), replacing the least-squares solver with a greedy approach that directly reads the offsets from the reference camera (Greedy approach), and using only the body parameters as $J_\text{sync}$ instead of body and hands (Body joints only). Results can be found in \Cref{tab:syncabl}.

\noindent \textbf{Results.} MedAE is at most $0.04$ frames for every variant on both datasets, so the MAE gaps come from a small number of failures rather than from the typical estimate; we therefore report both, and read the rate of estimates within one frame as the measure of how often a variant fails. We match rotations because a joint's position depends on the rotation of all its ancestors, so one bad estimate displaces an entire subtree; the ablation confirms this, with root-relative positions losing $5.5$ points on RICH and $1.6$ on EgoHumans. We take the median over the diagonal and weight the pairwise offsets by cycle consistency to tolerate subjects that leave the frame and pairs that disagree: the median costs $0.28$ frames of MAE on RICH, where scenes contain one subject, but is worth $4.9$ points on EgoHumans, where they contain $2$--$4$; the weights are worth $1.3$ points on RICH and are neutral on EgoHumans. Hand joints follow an opposite pattern, neutral on RICH and worth $2.2$ points on EgoHumans. We solve globally rather than reading the offsets directly from the reference camera because a single unreliable pair against the reference then propagates to no other camera; this holds on RICH, where the global solve gains $2.4$ points over the greedy variant, but not on EgoHumans, where every reference pair is reliable and the greedy variant gains $2.5$ points. Our configuration stays at $94.9\%$ on RICH and $97.0\%$ on EgoHumans, while almost every alternative falls below $94\%$ on at least one of the two: the Greedy approach to $92.5\%$ on RICH, the Mean diagonal to $92.1\%$ on EgoHumans, Uniform weights to $93.6\%$ on RICH and Root-relative to $89.4\%$ on RICH. The only variant not falling below $94\%$ is Body joints only, which still does not beat GHOST.

\section{Ablations on EgoHumans and Ego-Exo4D}
\label{app:additional_ablations}

\begin{table}[t]
\caption{\textbf{Error breakdown on EgoHumans and Ego-Exo4D.} We replace one component at a time with its ground-truth value, in metres. A dash in the Scale column indicates that no scale factor is needed, since ground-truth calibration is already metric. Camera estimation is the dominant source of error on EgoHumans, while scale estimation accounts for most of the error on Ego-Exo4D.} 
\label{tab:AblationErrorEgo}
\begin{center}
\small
\setlength{\tabcolsep}{4pt}
\begin{tabular}{lllccccc}
\toprule
& & & \multicolumn{3}{c}{\textbf{EgoHumans}} & \multicolumn{2}{c}{\textbf{Ego-Exo4D}} \\
\textbf{Cameras} & \textbf{Scale} & \textbf{Pose} & \textbf{W\textdagger} $\downarrow$ & \textbf{GA} $\downarrow$ & \textbf{PA} $\downarrow$ & \textbf{W\textdagger} $\downarrow$ & \textbf{PA} $\downarrow$ \\
\midrule
pred & pred & pred & 0.59 & 0.12 & 0.03 & 0.29 & 0.05 \\
pred & GT   & pred & 0.41 & 0.10 & 0.03 & 0.10 & 0.05 \\

GT   & --   & pred & 0.17 & 0.09 & 0.03 & 0.09 & 0.05 \\
\bottomrule
\end{tabular}
\end{center}
\end{table}

We repeat the same experiment detailed in Section 4.6 on EgoHumans and Ego-Exo4D. The results are reported in \Cref{tab:AblationErrorEgo}. We do not run the last experiment, the one in which we use ground-truth pose, for two reasons. On EgoHumans the ground truth is given as SMPL rather than SMPL-X parameters: since the two models share the body kinematic tree but not their rest-pose joint locations, transferring the pose would require a conversion in both directions, before placement and again for evaluation. On Ego-Exo4D no SMPL or SMPL-X annotation is available at all, only COCO keypoints.

\noindent\textbf{Results.} The failure mode differs between the two datasets. On EgoHumans, camera pose is the dominant source of error: replacing it with ground truth (after scale) yields the largest single drop in W-MPJPE\textdagger\ (0.41 to 0.17, $-59\%$), more than replacing the scale alone ($-30\%$); this mirrors RICH, although there scale had a smaller effect. On Ego-Exo4D, the opposite holds: replacing scale alone already accounts for most of the improvement ($-65\%$, from 0.29 to 0.10), while the subsequent camera substitution changes W-MPJPE\textdagger\ only marginally ($-10\%$), confirming that scale is the primary bottleneck there. 

\noindent \textbf{Scale estimation accuracy.} We measure the estimated scale factor $\hat{s}$ of Section 3.4 against the one implied by each dataset's ground-truth calibration. The median relative error is $0.8\%$ on RICH, $8.9\%$ on EgoHumans and $18.8\%$ on Ego-Exo4D, matching the ordering of the per-component ablation: scale is essentially solved on RICH and is the dominant source of error on Ego-Exo4D.

\noindent \textbf{Capture geometry. } This ordering tracks the datasets' capture geometry (\Cref{tab:DatasetCameras}). Our estimate is a ratio of inter-camera baselines, so its accuracy depends on how reliably each reconstruction recovers camera centres. Ego-Exo4D's cameras sit considerably closer to the subject than EgoHumans' ($2.93$ m vs $8.11$ m) and have the widest field of view of the three datasets, the regime in which MapAnything's camera estimates are least accurate. 

\section{Runtime and memory breakdown}
\label{app:runtime}
\begin{table}[t]
    \centering
    \caption{\textbf{Runtime and GPU usage breakdown.} We break down the cost of performing GHOST inference over all of its individual components, reporting their runtime in seconds and the peak GPU usage of each step. The SAM $3$D Body step also includes the MHR-to-SMPL-X converter. All the steps involving inference per-frame and per-view are the most time consuming, while models running over all the views at the same time reduce computational cost and deterministic operations are the most lightweight, accounting for less than $0.5\%$ of the total. A dash indicates that no meaningful per-stage peak can be reported: the whole pipeline runs in a single process, and the deterministic stages inherit memory still held by the upstream models rather than allocating it themselves. Their intrinsic footprint is negligible compared to other stages. }
    \begin{tabular}{lccc}
    \toprule
    \thead{Step} & \thead{Runtime} & \thead{Time\\share} & \thead{Peak \\ GPU (GiB)}\\
    \midrule     
    SAM$3$                               & 352.8 & 31.7\% & 11.13 \\
    SAM $3$D Body                        & 674.9 & 60.6\% & 10.74\\
    Synchronization                      & 1.5   & 0.1\% & --\\
    VGGT-$\Omega$ geometry               & 34.3  & 3.1\% & 15.24\\
    MapAnything scale                    & 46.3  & 4.2\% & 24.28\\
    Aggregation                          & 0.3   & 0.0\% & --\\
    Placement                            & 3.7   & 0.3\% & --\\
    \midrule
    Total                                & 1113.8 & & 24.28\\
    \bottomrule
    \end{tabular}
    \label{tab:runtime}
\end{table}
We report the runtime breakdown and the peak GPU usage of GHOST on one EgoHumans scene (\texttt{03\_fencing/005\_fencing}). The scene features $3$ annotated people, and we use $60$ frames for this analysis, applying random offsets as in Section 4.3 with a maximum shift of $10$ frames. We evaluate on a single NVIDIA GH$200$ GPU. The runtimes and the GPU usage are reported in \Cref{tab:runtime}. We did not compare to competitors since CHROMM did not release public code and HSfM only works on single frames instead of videos.

\noindent \textbf{Results.} Body parameter estimation and people detection are the heaviest steps in terms of computational time, since they run per-frame and per-camera, but in practice we run them in parallel across multiple GPUs (here we report single-GPU times to give a clean per-component breakdown). VGGT-$\Omega$ and MapAnything estimates are faster, since they process all views in a single forward pass per frame, although their GPU consumption is heavier, with peaks of $24$ GiB. The deterministic stages (synchronization, aggregation and placement) are fast since they involve closed-form operations only and together account for less than $0.5\%$ of the total runtime. Their peak GPU memory is not reported: since the pipeline runs in a single process, the memory attributed to them is carried over from the upstream models rather than allocated by these stages, whose intrinsic footprint is negligible compared to upstream models. Reported times also include model loading and unloading, which is an implementation constraint rather than an algorithmic cost.
\begin{figure}
    \centering
    \includegraphics[width=\linewidth]{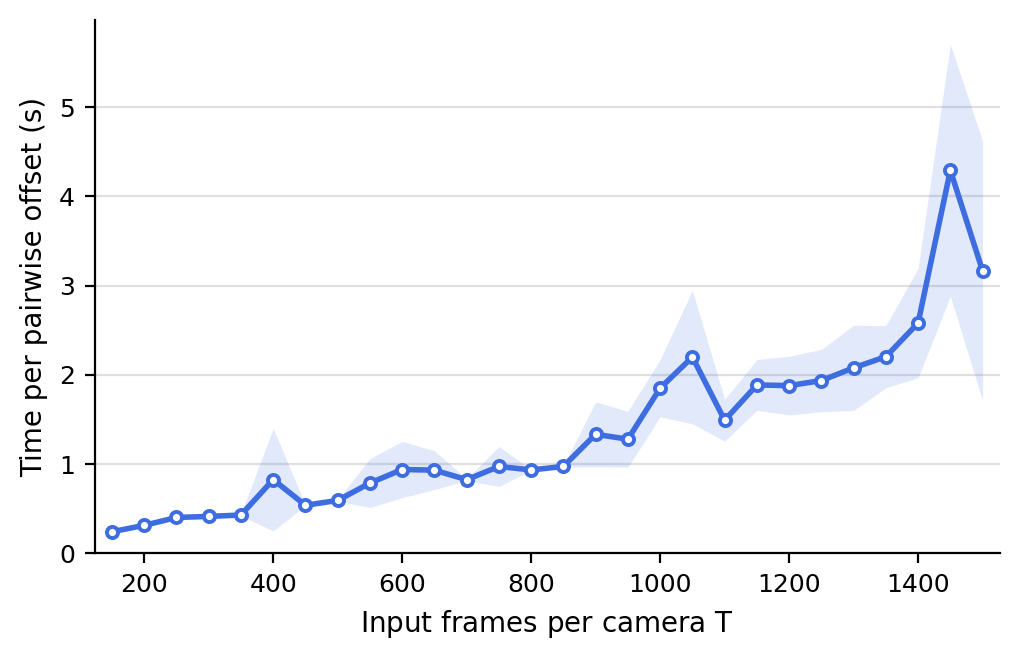}
    \caption{\textbf{Synchronization wall-clock.} We measure the average pairwise computation time and its standard deviation. Due to the operation being batched on GPU, the runtime grows more slowly than $\mathcal{O}(T^2)$, despite the quadratic complexity of the algorithm.}
    \label{fig:syncruntime}
\end{figure}

\noindent\textbf{Synchronization algorithm runtime.} We also evaluated the complexity of the pairwise offset estimate described in \Cref{alg:pairwise} on a scene with $K=4$ cameras. Although the complexity is $\mathcal{O}(P\cdot T^2 \cdot |J_\text{sync}|)$, the computation and scan of the cost matrix is performed as a single batched GPU operation, for which the measured wall-clock grows more slowly than the $\mathcal{O}(T^2)$ worst case in the measured range, reaching under $2$ seconds per pairwise offset even when using $T=1000$ frames. We plot the average pairwise wall-clock and its standard deviation in \Cref{fig:syncruntime}.

\end{document}